\documentclass[10pt,conference,a4paper,twocolumn]{IEEEtran}
\IEEEoverridecommandlockouts

\usepackage{cite}
\usepackage{amsmath,amssymb,amsfonts}
\usepackage{algorithmic}
\usepackage{graphicx}
\usepackage{textcomp}
\usepackage{xcolor}
\usepackage{url}
\usepackage{placeins}
\usepackage{multirow}
\def\BibTeX{{\rm B\kern-.05em{\sc i\kern-.025em b}\kern-.08em
    T\kern-.1667em\lower.7ex\hbox{E}\kern-.125emX}}

\begin{document}
\setlength{\floatsep}{3pt plus 2pt minus 2pt}

\title{EDICT: Event-Driven RRAM-CIM for Reliable Binarized Temporal Spiking Network Inference}
\author{%
    \IEEEauthorblockN{%
        Fatemeh Shirinzadeh\IEEEauthorrefmark{1},
        Mahdi Taheri\IEEEauthorrefmark{4}\IEEEauthorrefmark{6},
        Saeideh Shirinzadeh\IEEEauthorrefmark{1}\IEEEauthorrefmark{2},
        Michael Huebner\IEEEauthorrefmark{4},
        and Rolf Drechsler\IEEEauthorrefmark{1}\IEEEauthorrefmark{3}
    }
    \IEEEauthorblockA{\small
        \IEEEauthorrefmark{1}German Research Centre for Artificial Intelligence (DFKI), Bremen, Germany\\
        \IEEEauthorrefmark{2}Fraunhofer ISI, Karlsruhe, Germany
        \quad
        \IEEEauthorrefmark{3}University of Bremen, Bremen, Germany\\
        \IEEEauthorrefmark{4}Humboldt University of Berlin, Berlin, Germany
        \quad
        \IEEEauthorrefmark{6}TalTech, Tallinn, Estonia\\
        \footnotesize
        \{fatemeh.shirinzadeh, saeideh.shirinzadeh\}@dfki.de,
        \{mahdi.taheri, michael.huebner\}@hu-berlin.de,
        drechsler@uni-bremen.de
    }
}
\maketitle
\begin{abstract}
This paper presents EDICT, an event-driven RRAM compute-in-memory (CIM) architecture for binarized temporal spiking neural networks. EDICT exploits temporal sparsity by activating crossbar rows only upon presynaptic spike events. On MNIST, activity-scaled NeuroSim estimates indicate latency and energy reductions of $3.92\times$ and $3.88\times$, respectively, compared with conventional time-stepped CIM execution.
With 11-bit sensing, EDICT achieves 99.96\% software-reference agreement under the FPGA verification criterion and 97.1\% earliest-spike membership accuracy under the BS4NN evaluation protocol, at an estimated energy of 374.4~nJ per inference.
Under 20\% conductance variation, mean membership accuracy remains at 95.37\% after threshold calibration.
\end{abstract}



\section{Introduction}

The energy and latency of modern neural-network inference are increasingly dominated by data movement rather than computation. In conventional von Neumann architectures, synaptic weights are repeatedly transferred between memory and processing units, making matrix--vector multiplication a major bottleneck, particularly for resource-constrained edge systems.

\emph{Spiking neural networks~(SNNs)} offer an attractive alternative by processing sparse spike events instead of dense multi-bit activations. Among various encoding schemes, \emph{time-to-first-spike~(TTFS)} coding allows each neuron to emit at most one spike during inference, naturally enabling event-driven computation~\cite{THORPE2001,Zhao2024}. \emph{Binarized spiking neural networks~(BS4NNs)} further improve hardware efficiency by restricting synaptic weights to $\pm1$, replacing multiplications with simple additions and subtractions while preserving temporal inference~\cite{Kheradpisheh2022}. 
Although BS4NN substantially reduces computational complexity, 
its hardware efficiency is still limited by the movement of synaptic weights between memory and processing units.
\emph{Compute-in-Memory~(CIM)} using emerging devices such as \emph{Resistive RAM~(RRAM)} addresses this limitation by storing weights directly inside crossbar arrays and performing vector--matrix accumulation in memory~\cite{nguyen_2020,hu2012hardware,shafiee2016iscaac,chi2106prime}.
Previous RRAM-based accelerators have demonstrated significant improvements in energy efficiency for neural and spiking applications~\cite{Spiking_tang_2015,apolinario2023adcless}. 
However, conventional time-stepped RRAM-CIM execution evaluates mapped layers at each TTFS time step, regardless of spike activity, leaving the temporal sparsity of TTFS underexploited. Efficiently mapping temporal BS4NN inference onto RRAM-CIM therefore remains challenging because classification depends not only on accumulated synaptic input but also on the precise timing of neuron firing. Consequently, limited ADC precision and RRAM non-idealities can perturb spike timing and degrade inference accuracy, making reliability a central design concern.

To address these challenges, we propose EDICT, an event-driven RRAM-CIM architecture that exploits the temporal sparsity of BS4NN inference while accounting for ADC quantization and RRAM non-idealities. 

The main contributions of this paper are summarized as follows:
\begin{itemize}
    \item An event-driven RRAM-CIM architecture for TTFS-based BS4NN inference, where recorded spike-event activity is used to scale hardware cost instead of assuming dense time-step execution.
    \item An ADC-aware reliability framework that models quantization, conductance variation, drift, and stuck-at faults during inference.
  \item A validation-guarded threshold-calibration method and a near-threshold adaptive ADC mode to mitigate quantization errors without network retraining or RRAM reprogramming.
   \item A NeuroSim-based hardware evaluation against an FPGA BS4NN baseline, reporting classification accuracy, software-reference agreement~(SRA), energy, latency, and area across different ADC resolutions.
\end{itemize}


The remainder of this paper is organized as follows. Section~\ref{sec:preliminaries} introduces TTFS encoding and the BS4NN inference model. Section~\ref{sec:proposed_architecture} presents the EDICT architecture, Section~\ref{sec:experimental_evaluation} reports the experimental results, and Section~\ref{conclusion} concludes the paper.

\section{Preliminaries}
\label{sec:preliminaries}

\subsection{Time-to-First-Spike (TTFS) Encoding}
\label{subsec:ttfs_encoding}

Temporal spiking neural networks encode information in the timing of spike events rather than their firing rates. BS4NN adopts a TTFS encoding scheme, in which each input neuron emits at most one spike during the inference window~\cite{THORPE2001,Zhao2024,sekonji_BS4NN}.

For an input pixel intensity \(I_i\), the corresponding spike time is computed as
\begin{equation}
t_i = I_{\max} - I_i,
\label{eq:ttfs}
\end{equation}
where \(I_{\max}=255\) for 8-bit grayscale images. Higher pixel intensities produce earlier spikes, while lower intensities produce later spikes~\cite{sekonji_BS4NN}. The non-firing state is represented by $t_{\max}=255$ for FPGA-compatible verification and $t_{\max}=256$ for BS4NN software evaluation. 

\subsection{BS4NN Temporal Inference Model}
\label{subsec:bs4nn_temporal_model}
BS4NN performs inference using temporally encoded spike events and binary synaptic weights, enabling classification through progressive spike-driven integration rather than conventional multi-bit multiply-accumulate operations~\cite{Kheradpisheh2022}.
The network employs non-leaky integrate-and-fire (IF) neurons~\cite{Gerstner2002} with binary synaptic weights \(w_{ij}\in\{-1,+1\}\). During inference, spike events are processed in chronological order according to their firing times.

At each event time \(t\), the set of active presynaptic neurons is defined as
\begin{equation}
\mathcal{S}(t)=
\left\{
i \mid t_i=t,\; t_i<t_{\max}
\right\},
\label{eq:active_set}
\end{equation}
where \(t_i\) denotes the spike time of neuron \(i\), and neurons that do not fire within the observation window are assigned \(t_{\max}\).
The membrane potential of postsynaptic neuron \(j\) is updated as
\begin{equation}
V_j(t)=V_j(t^-)+\sum_{i\in\mathcal{S}(t)}w_{ij},
\label{eq:if_update}
\end{equation}
where \(V_j(t^-)\) denotes the membrane potential immediately before processing the events at time \(t\). Since the neuron model is non-leaky, previously accumulated membrane potential is preserved throughout inference.

A neuron fires at most once when its membrane potential reaches \(\theta_j\); otherwise, its spike time is set to \(t_{\max}\). The earliest-spiking output neurons form the candidate classes. If none fires, the neuron with the highest recorded membrane potential determines the class~\cite{Kheradpisheh2022,sekonji_BS4NN}.


\section{EDICT: Event-Driven RRAM-CIM Architecture}
\label{sec:proposed_architecture}

\subsection{System Overview}
\label{subsec:system_overview}



\begin{figure*}[t]
  \centering
  \includegraphics[width=0.95\linewidth]{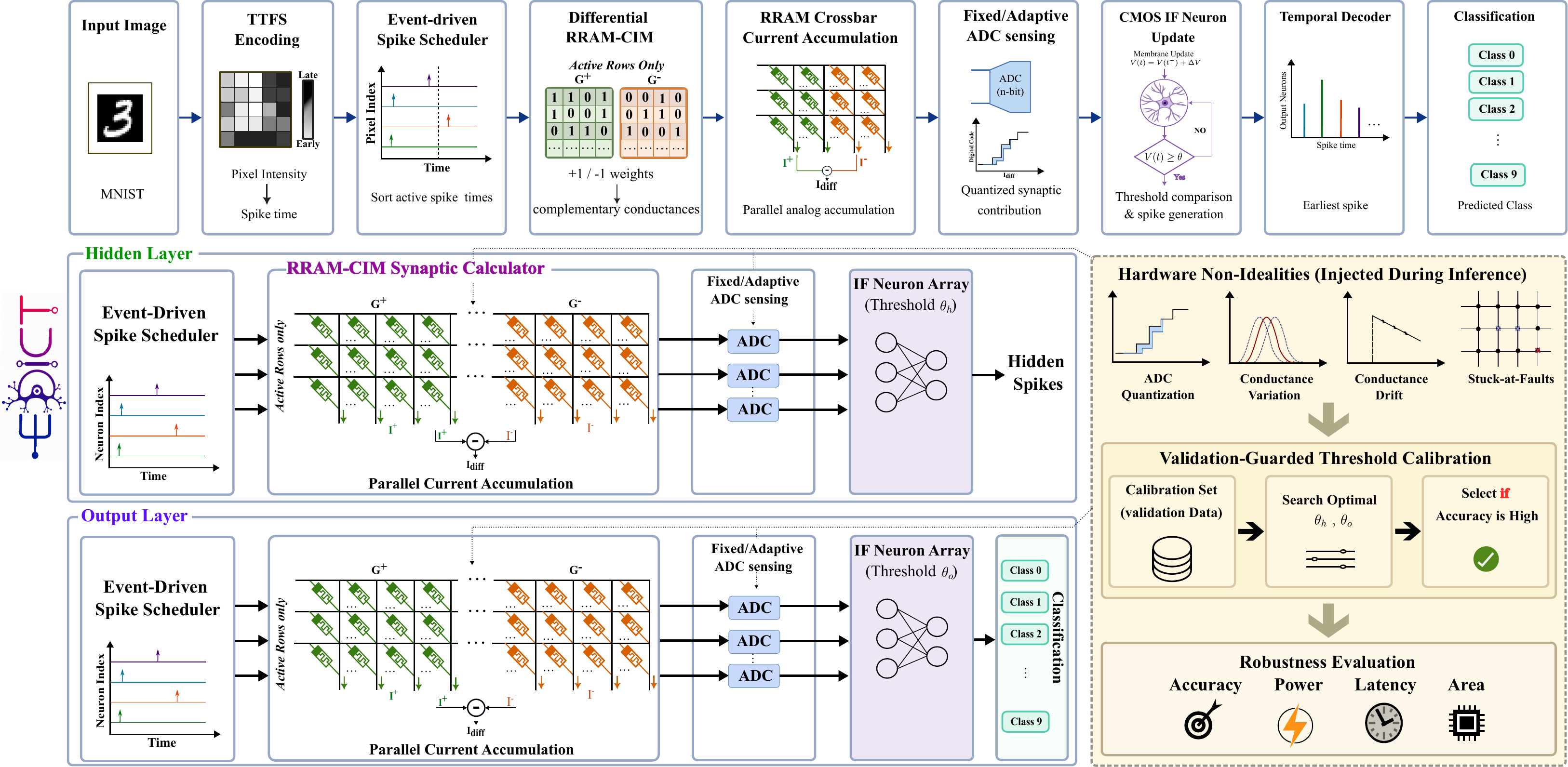}
\caption{Overview of EDICT, the proposed event-driven RRAM-CIM architecture for BS4NN inference} 
  \label{fig:framework}
\end{figure*}

Fig.~\ref{fig:framework} illustrates EDICT, the proposed event-driven RRAM-CIM architecture for BS4NN inference. The architecture partitions inference between an RRAM-based CIM engine and a digital CMOS backend. RRAM crossbar arrays store binary synaptic weights as differential-conductance pairs and perform the dominant synaptic accumulation, while the CMOS backend maintains membrane potentials, evaluates thresholds, generates output spikes, and coordinates event-driven execution.

During inference, input pixels are converted into TTFS spike events. Instead of evaluating the network at every time step, an event scheduler activates only crossbar rows corresponding to neurons that spike at the current event time. The resulting differential column currents are sensed, digitized, and forwarded to CMOS neuron logic for membrane-potential updates and spike generation. This partitioning exploits RRAM-CIM parallelism and data locality for synaptic computation while retaining stateful and control-intensive functions in digital CMOS, avoiding the activation of inactive rows and reducing peripheral activity.
\subsection{Differential RRAM-CIM Mapping}
\label{subsec:differential_rram_mapping}

BS4NN employs binary signed synaptic weights, whereas RRAM devices can represent only non-negative conductance values. To preserve the signed synaptic operation in hardware, each logical weight is mapped to a differential conductance pair, \(G^{+}_{ij}\) and \(G^{-}_{ij}\). Differential encoding is widely adopted in RRAM-CIM accelerators for representing signed weights using non-negative memory devices~\cite{shafiee2016iscaac,peng2020neurosim,chi2106prime}. In this mapping, the sign of the synapse is determined by the conductance imbalance between the two cells rather than by either cell alone.

A positive synaptic weight is encoded as
\begin{equation}
w_{ij}=+1
\Rightarrow
\left(G^{+}_{ij},G^{-}_{ij}\right)
=
\left(G_{\mathrm{ON}},G_{\mathrm{OFF}}\right),
\label{eq:rram_positive_weight}
\end{equation}
whereas a negative synaptic weight is encoded as
\begin{equation}
w_{ij}=-1
\Rightarrow
\left(G^{+}_{ij},G^{-}_{ij}\right)
=
\left(G_{\mathrm{OFF}},G_{\mathrm{ON}}\right).
\label{eq:rram_negative_weight}
\end{equation}
Thus, the normalized effective weight represented by the differential pair is
\begin{equation}
w_{ij}
=
\frac{G^{+}_{ij}-G^{-}_{ij}}
     {G_{\mathrm{ON}}-G_{\mathrm{OFF}}}.
\label{eq:rram_weight_encoding}
\end{equation}
During inference, each active presynaptic spike applies a read voltage to its corresponding crossbar row. Let \(a_i(t)\in\{0,1\}\) indicate whether neuron \(i\) emits a spike at time \(t\). The applied row voltage is
\begin{equation}
V_i(t)=V_{\mathrm{read}}a_i(t).
\label{eq:row_voltage}
\end{equation}
According to Ohm's law, each activated RRAM cell generates a current proportional to its conductance. These cell currents are accumulated along each column according to Kirchhoff's current law, producing the positive and negative column currents of postsynaptic neuron \(j\),
\begin{equation}
I_j^{+}(t)=\sum_i V_i(t)G_{ij}^{+},
\qquad
I_j^{-}(t)=\sum_i V_i(t)G_{ij}^{-}.
\label{eq:column_currents}
\end{equation}
The signed synaptic contribution is obtained by differential sensing:
\begin{equation}
I_j^{\mathrm{diff}}(t)
=
I_j^{+}(t)-I_j^{-}(t).
\label{eq:differential_current}
\end{equation}
Substituting the differential encoding into the sensed current gives
\begin{equation}
I_j^{\mathrm{diff}}(t)
=
V_{\mathrm{read}}
\left(G_{\mathrm{ON}}-G_{\mathrm{OFF}}\right)
\sum_i a_i(t)w_{ij}.
\label{eq:rram_weighted_sum}
\end{equation}
Equation~(\ref{eq:rram_weighted_sum}) shows that the differential RRAM crossbar directly realizes the weighted accumulation of BS4NN in the analog current domain. The constant scaling factor \(V_{\mathrm{read}}(G_{\mathrm{ON}}-G_{\mathrm{OFF}})\) is incorporated into the analog sensing interface and compensated by the firing-threshold configuration of neurons.  After ADC quantization, the digitized synaptic contribution is forwarded to the CMOS neuron logic, where it updates the membrane potential according to (\ref{eq:if_update}) before threshold evaluation.
\subsection{Event-Driven Row Activation}
\label{subsec:event_driven_row_activation}
The differential mapping described above defines how each synaptic event is computed within the RRAM crossbar. 
The remaining design question is determining when the crossbar should be activated during inference. Conventional time-stepped CIM implementations evaluate the mapped layers at every time step within the observation window, regardless of whether valid spike events are present. Such dense execution results in unnecessary row activations, ADC conversions, and peripheral switching activity. Instead, the proposed architecture exploits the temporal sparsity of BS4NN and activates the crossbar only when valid spike events occur.

At each event time \(t\), the event scheduler identifies the active presynaptic set according to Eq.~(\ref{eq:active_set}). For a layer with \(T\) possible time steps, a conventional time-stepped implementation performs \(T\) crossbar evaluations per inference, whereas the proposed event-driven execution requires at most \(|\mathcal{T}_{\mathrm{event}}|\) evaluations, where
\begin{equation}
\mathcal{T}_{\mathrm{event}} =\left\{
t \mid \mathcal{S}(t)\neq\emptyset
\right\},
\label{eq:event_time_set}
\end{equation}
denotes the set of event times containing at least one presynaptic spike. Accordingly, the reduction in crossbar evaluation count is
\begin{equation}
R_{\mathrm{eval}}
=
\frac{T}{|\mathcal{T}_{\mathrm{event}}|}.
\label{eq:event_reduction}
\end{equation}
This factor represents the reduction relative to time-stepped execution before accounting for early termination when all postsynaptic neurons have fired.
End-to-end latency and energy improvements also depend on ADC conversions, interconnect activity, and digital neuron processing. Therefore, the experimental evaluation applies event-activity scaling to the NeuroSim layer estimates rather than treating \(R_{\mathrm{eval}}\) as the overall system speedup.

Only the rows corresponding to neurons in \(\mathcal{S}(t)\) are driven by the read voltage. Presynaptic neurons sharing the same spike time are activated simultaneously, allowing their synaptic contributions to be accumulated in parallel by the RRAM columns. If no neuron spikes at time \(t\), both the crossbar and the ADC interface remain idle.

Consequently, inference advances through the ordered sequence of observed spike events rather than scanning every time step within the observation window.
This event-driven execution reduces crossbar accesses, ADC conversions, interconnect activity, and dynamic energy.
In the evaluation, the activity reduction is extracted from the generated inference spike traces and used to scale the corresponding layer-level latency and energy estimated by NeuroSim.
\subsection{ADC-Aware Temporal Sensing}
\label{subsec:adc_sensing}

The differential column current produced by the RRAM crossbar must be digitized before updating the CMOS-stored membrane potential. ADCs are one of the major bottlenecks in analog CIM because their energy, area, and latency increase with resolution~\cite{apolinario2023adcless,andrulis2024adcmodel,peng2020neurosim}. However, reducing ADC precision increases quantization error, which can perturb BS4NN spike timing and degrade accuracy~\cite{xiao2022accuracy,peng2020neurosim}. For an \(n\)-bit ADC, the digitized synaptic increment is modeled as
\begin{equation}
\Delta V_j(t)=Q_n\!\left(I_j^{\mathrm{diff}}(t)\right),
\label{eq:adc_quantization}
\end{equation}
where \(Q_n(\cdot)\) denotes signed ADC quantization. The resulting \(\Delta V_j(t)\) is used in the membrane-potential update of Eq.~(\ref{eq:if_update}).

To reduce the cost of uniformly high-resolution sensing, the proposed framework evaluates a near-threshold adaptive ADC scheme. A low-resolution ADC first produces a tentative increment \(\widetilde{\Delta V}_j(t)\), giving the tentative membrane potential \(\widetilde{V}_j(t)=V_j(t^-)+\widetilde{\Delta V}_j(t)\).
For neurons that have not yet fired, the full-resolution 11-bit ADC~(ADC11) is invoked only when

\begin{equation}
\left|\widetilde{V}_j(t)-\theta_j\right|
\le m,
\label{eq:adaptive_adc_margin}
\end{equation}
where \(\theta_j\) is the firing threshold of neuron \(j\), and \(m\) is the near-threshold refinement margin. Events outside this margin retain the low-resolution result, while near-threshold events are refined using ADC11. Assuming progressive ADC conversion reuse, energy and latency are estimated using the layer-specific fractions of conversions and executed read cycles requiring refinement, respectively. Adaptive sensing assumes the same ADC hardware provisioning as fixed ADC11.

\subsection{Hardware Non-Ideality Modeling}
\label{subsec:nonideality_model}

To evaluate reliability beyond ideal RRAM-CIM operation, the proposed framework injects hardware non-idealities during inference. RRAM-based compute-in-memory systems are affected by conductance variation, retention-induced drift, and permanent cell faults, which perturb analog current accumulation and degrade neural-network inference accuracy~\cite{xiao2022accuracy,peng2020neurosim}. Accordingly, we consider three device-level non-idealities that directly perturb the differential conductance pairs: conductance variation, conductance drift, and permanent stuck-at faults. These effects modify the effective differential current in Eq.~(\ref{eq:differential_current}) and may consequently alter membrane integration, spike timing, and the final classification result.

Let \(G_{ij}^{\mathrm{ideal}}\) denote the programmed conductance of an RRAM cell. 
Conductance variation, representing device-to-device programming uncertainty, is modeled as
\begin{equation}
G_{ij}
=
G_{ij}^{\mathrm{ideal}}
\max(0,1+\delta_{ij}),
\qquad
\delta_{ij}\sim\mathcal{N}(0,\sigma^2),
\label{eq:conductance_variation}
\end{equation}
where \(\sigma\) denotes the relative standard deviation of conductance variation.
Conductance drift, representing retention- and aging-induced conductance degradation, is modeled as
\begin{equation}
G_{ij}
=
G_{ij}^{\mathrm{ideal}}(1-u_{ij}),
\qquad
u_{ij}\sim\mathcal{U}(0,d),
\label{eq:conductance_drift}
\end{equation}

where \(d\) denotes the maximum drift level.
Permanent cell failures are modeled as stuck-at-LRS or stuck-at-HRS faults,
\begin{equation}
G_{ij}=
\begin{cases}
G_{\mathrm{ON}}, & \text{stuck-at-LRS},\\[-2pt]
G_{\mathrm{OFF}}, & \text{stuck-at-HRS},\\[-2pt]
G_{ij}^{\mathrm{ideal}}, & \text{otherwise}.
\end{cases}
\label{eq:stuck_faults}
\end{equation}

The corresponding non-ideal conductances are applied to both the \(G^{+}\) and \(G^{-}\) arrays before inference. The resulting perturbed differential currents are subsequently propagated through ADC quantization, membrane-potential integration, spike generation, and temporal decoding. System-level reliability is then evaluated across multiple independently generated hardware realizations.
\subsection{Validation-Guarded Threshold Calibration}
\label{subsec:threshold_calibration}
ADC quantization and RRAM non-idealities perturb the sensed synaptic increments and shift membrane-potential trajectories. Consequently, the nominal firing thresholds obtained from software training may become suboptimal after hardware mapping. To compensate for this mismatch without retraining the network or reprogramming the RRAM arrays, the proposed framework calibrates only the digitally stored thresholds of the hidden and output layers.

For each hardware realization, candidate hidden- and output-layer thresholds, i.e., $(\theta_h,\theta_o)$, are evaluated on a labeled calibration subset $\mathcal{D}_{\mathrm{cal}}$, and the best pair is selected as
\begin{equation}
(\theta_h^{*},\theta_o^{*})
=
\arg\max_{\theta_h,\theta_o}
\operatorname{Acc}
\left[
f_{\mathrm{RRAM}}
\left(
\mathcal{D}_{\mathrm{cal}};
\theta_h,\theta_o,\boldsymbol{\eta}
\right)
\right].
\label{eq:threshold_calibration}
\end{equation}
Here, $\mathrm{Acc}$ denotes the earliest-spike membership accuracy defined in Section~\ref{subsec:experimental_setup}.
The function $f_{\mathrm{RRAM}}(\cdot)$ denotes hardware-aware inference using the mapped RRAM-CIM model, and $\eta$ denotes the sampled ADC quantization and RRAM non-ideality conditions.
To mitigate overfitting, the selected thresholds are validated on a separate subset $\mathcal{D}_{\mathrm{val}}$ and retained only if their validation accuracy exceeds that of the nominal thresholds. Otherwise, the nominal thresholds are restored.
Since calibration updates only digital threshold registers, it requires neither network retraining nor RRAM reprogramming and incurs no inference-time overhead. Thus, it serves as a lightweight post-mapping correction for ADC quantization and device mismatch.
\section{Experimental Evaluation}
\label{sec:experimental_evaluation}
\subsection{Experimental Setup}
\label{subsec:experimental_setup}

We evaluate a fully connected BS4NN topology with
784 input neurons, 600 hidden neurons, and 10 output
neurons on MNIST~\cite{mnist}. The offline-trained
binary weights are mapped directly to differential
RRAM conductance pairs without retraining. The nominal
hidden- and output-layer thresholds are $\theta_h=25$
and $\theta_o=12$, respectively.

Functional inference and hardware-aware simulations
are implemented in Python and C++. The MNIST test
set is partitioned into 1,000 calibration, 1,000
validation, and 8,000 evaluation samples.
Following BS4NN~\cite{Kheradpisheh2022}, a
classification is correct if the ground-truth
class belongs to the earliest-spiking candidate
set. If no output fires, the maximum membrane
potential at $t_{\max}-3$ determines the class.
Calibration maximizes membership accuracy subject
to validation. Software-reference agreement (SRA)
follows the FPGA verification criterion, accepting
the reference class among up to five earliest-spiking
outputs. Deterministic top-1 decoding resolves ties
by the highest membrane potential at firing time,
followed by the lowest neuron index.

For each non-ideality condition, 30 independent
hardware realizations are evaluated. Hardware
estimates are obtained using NeuroSim
V1.4~\cite{NeuroSim} with its default 1T1R RRAM
cell model. Reliability simulations use normalized
conductance pairs ($G_{\mathrm{ON}}=1$,
$G_{\mathrm{OFF}}\approx0$). Layer-level energy
and latency are scaled using the recorded crossbar
activity of each configuration.
\subsection{Comparison with Conventional CIM Execution}
\label{subsec:event_activity}

To demonstrate the benefit of the proposed event-driven execution, Table~\ref{tab:event_activity} compares the proposed architecture with a conventional time-stepped CIM implementation using the same BS4NN network, 11-bit ADC configuration, and NeuroSim hardware model. The conventional implementation evaluates all 255 TTFS time steps in each layer, whereas the proposed scheduler activates the crossbar only for valid spike events. As a result, the average number of crossbar evaluations is reduced from 510 to 101.03 per inference, achieving 3.92$\times$ lower latency, 3.88$\times$ lower energy consumption, and 3.92$\times$ higher throughput.

\begin{table}[t]
\centering
\caption{Comparison between conventional time-stepped CIM
execution and the proposed event-driven CIM execution}
\label{tab:event_activity}
\setlength{\tabcolsep}{2pt}
\scriptsize
\resizebox{\columnwidth}{!}{
\begin{tabular}{lcccc}
\hline
Execution & Crossbar & Latency & Energy & Throughput \\
Mode & Read Cycles & (ms) & (nJ) & (FPS) \\
\hline
\rule{0pt}{3mm}Conventional time-stepped CIM
& 510.00 & 1.785 & 1451.6 & 560 \\
Proposed event-driven CIM
& 101.03 & 0.455 & 374.4 & 2198 \\
Improvement
& 5.05$\times$ & 3.92$\times$ & 3.88$\times$ & 3.92$\times$ \\
\hline
\end{tabular}
}
\end{table}

\subsection{Comparison with the FPGA Baseline}
\label{baseline_comparison}
To evaluate the hardware benefits of the proposed RRAM-CIM compute engine against the FPGA-based BS4NN implementation~\cite{sekonji_BS4NN}, Table~\ref{tab:starting_point_comparison} includes two FPGA entries: one for the full SoC (RISC-V processor, memories, control logic, and SNN engine) and one isolating the SNN core power from the breakdown in~\cite{sekonji_BS4NN}.
With an 11-bit ADC, the proposed RRAM-CIM
implementation achieves 99.96\% SRA under the original FPGA verification
criterion. Following the earliest-spike membership criterion of BS4NN~\cite{Kheradpisheh2022}, EDICT achieves 97.1\% MNIST accuracy, while deterministic single-winner decoding under the FPGA-compatible timing convention yields 96.24\% top-1 accuracy. The FPGA reference reports 97.0\% accuracy and power consumption of 72.0~mW for the complete SoC
and 57.0~mW for the SNN core. The proposed RRAM-CIM compute engine has an estimated average power of 0.823~mW, approximately $69\times$ lower than that of the FPGA SNN core.

\subsection{Comparison with Related RRAM-CIM SNN Accelerators}

Table~\ref{tab:related_cim_snn} compares EDICT with
representative RRAM-based SNN accelerators evaluated
on MNIST. Valentian et al.~\cite{valentian2019rramsnn}
and El Arrassi et al.~\cite{elarrassi2022rramcim}
report energy per spike, while EDICT achieves 97.1\%
membership accuracy at an estimated 374.4~nJ per
inference using 11-bit sensing. Differences in decoding
criteria, network architecture, and energy-accounting
scope limit direct comparisons across designs.
\vspace{-2mm}

\subsection{ADC Resolution and Calibration}
\label{subsec:adc_sweep}

Table~\ref{tab:adc_sweep} highlights the
accuracy--energy trade-off across ADC resolutions.
While 11-bit sensing achieves 97.1\% accuracy,
reducing the resolution to 10 and 9 bits saves
8.7\% and 19.8\% of inference energy, respectively,
while retaining calibrated accuracies above 94\%.
The largest calibration gain occurs at 8 bits,
where membership accuracy increases from 61.78\%
to 92.64\%. This recovery is partly attributed
to simultaneous earliest spikes, observed in
78.18\% of calibrated samples. Under deterministic
single-winner decoding, ADC8 achieves 76.23\%
top-1 accuracy, highlighting the impact of spike
ambiguity at coarse sensing resolutions.

\subsection{Reliability Under RRAM Non-Idealities}
\label{subsec:rram_robustness_results}
Table~\ref{tab:device_reliability} evaluates the reliability of EDICT under RRAM non-idealities using 11-bit sensing. 
For each condition, we report the mean membership accuracy, standard deviation, and 5th-percentile accuracy across 30 hardware realizations after validation-guarded threshold calibration.

Mean membership accuracy exceeds 96\% for conductance variation up to 10\%, drift up to 20\%, and stuck-at fault rates up to 2\%. Among the evaluated non-idealities, conductance variation has the most pronounced impact. At 40\% variation, mean accuracy drops to 88.42\%, with a standard deviation of 2.20 percentage points, indicating greater sensitivity to device-to-device variability.



\subsection{Adaptive ADC Results}
\label{subsec:adaptive_adc_results}

Table~\ref{tab:adaptive_adc} compares fixed-resolution
sensing with selective ADC11 refinement. The refinement
margin $m\in\{1,2,4,8\}$ is selected based on validation
membership accuracy, yielding $m=4$, $1$, and $8$ for
ADC10, ADC9, and ADC8, respectively.

Adaptive ADC10 improves membership accuracy from
94.70\% to 95.50\% while reducing estimated energy
consumption from 341.7 to 337.7~nJ due to changes
in temporal activity. However, the simultaneous-spike
rate increases from 3.40\% to 67.76\%, accompanied
by a decline in deterministic top-1 accuracy from
93.68\% to 84.13\%. Adaptive ADC9 exhibits negligible
refinement activity and provides no accuracy gain.

The most favorable accuracy recovery occurs at ADC8,
where adaptive sensing improves membership accuracy
from 92.64\% to 93.56\% and deterministic top-1
accuracy from 76.23\% to 84.20\%, with a 2.9\%
energy overhead. Although refinement affects only
4.15\% of conversions, its distribution across
multiple crossbar evaluations increases latency
from 0.329 to 0.437~ms.
\begin{table*}[t]
\centering
\caption{Performance comparison between the proposed RRAM-CIM implementation and the FPGA-based BS4NN implementation~\cite{sekonji_BS4NN}.}
\label{tab:starting_point_comparison}
\small
\begin{tabular}{lccccccc}
\hline
Platform & Architecture & Acc. & Avg. Power & Energy/Inference & Latency & Throughput & Area \\
& & (\%) & (mW) & (nJ) & (ms) & (FPS) & (mm$^2$) \\
\hline
\rule{0pt}{3mm}FPGA RISC-V SNN SoC~\cite{sekonji_BS4NN} & 784--600--10 & 97.0 & 72.0 & 51700 & 0.718 & 1392 & -- \\
FPGA SNN core~\cite{sekonji_BS4NN} & 784--600--10 & 97.0 & 57.0 & -- & -- & -- & -- \\
RRAM-CIM (ADC11) & 784--600--10 & 97.1 & 0.823 & 374.4 & 0.455 & 2198 & 21.40 \\
\hline
\end{tabular}
\end{table*}
\begin{table}[t]
\centering
\caption{Comparison with representative RRAM/CIM SNN accelerators.}
\label{tab:related_cim_snn}
\setlength{\tabcolsep}{1pt}
\scriptsize
\resizebox{\columnwidth}{!}{%
\begin{tabular}{l|c|c|c|c}
\hline
Work & Hardware & Coding / Model & Accuracy & Energy Metric \\
\hline
\rule{0pt}{3mm}Valentian et al.~\cite{valentian2019rramsnn} 
& RRAM SNN & Analog SNN & 84\% & 3.6 pJ/spike \\
El Arrassi et al.~\cite{elarrassi2022rramcim}
& RRAM-CIM & Poisson/STDP & 95\% & 20 fJ/spike \\
EDICT (This work)
& RRAM-CIM & TTFS/binary SNN & 97.1\% & 374.4~nJ/inference\\
\hline

\end{tabular}
}
\end{table}
\begin{table}[!t]
\centering
\caption{ADC-resolution sweep with threshold calibration and activity-scaled NeuroSim estimates.}
\label{tab:adc_sweep}
\setlength{\tabcolsep}{2pt}
\scriptsize
\resizebox{\columnwidth}{!}{%
\begin{tabular}{c|ccc|cccc}
\hline
ADC & Nominal & Calibrated & Recovery & Latency & Throughput  & Energy & Area \\
bits & Acc. (\%) & Acc. (\%) & (pp) & (ms) & (FPS)& (nJ) & (mm$^2$) \\
\hline
\rule{0pt}{3mm}11 & 97.1 & 97.1 & 0.00 & 0.455 & 2198 & 374.4 & 21.40 \\
10 & 94.66 & 94.70 & 0.04 & 0.422 & 2370 & 341.7 & 20.29 \\
9 & 90.96 & 95.53 & 4.57 & 0.370 & 2703 & 300.2 & 19.17 \\
8 & 61.78 & 92.64 & 30.86 & 0.329 & 3037 & 266.4 & 18.05 \\
\hline
\end{tabular}
}
\end{table}

\begin{table}[!h]
\centering
\caption{Reliability under RRAM device non-idealities after threshold calibration using the 11-bit ADC configuration.}
\small
\renewcommand{\arraystretch}{0.9}
\label{tab:device_reliability}
\begin{tabular}{llccc}
\hline
\rule{0pt}{2mm}Non-Ideality & Condition & Mean & Std. & 5th Perc. \\
 &  & Acc. & (pp) & Acc. \\
\hline
\rule{0pt}{3mm}None&Ideal & 97.1 & 0.00 & 97.1 \\
\hline
\rule{0pt}{3mm}Variation & 5\% & 96.83 & 0.08 & 96.68 \\
          & 10\% & 96.59 & 0.16 & 96.36 \\
          & 20\% & 95.37 & 0.49 & 94.47 \\
          & 40\% & 88.42 & 2.20 & 85.47 \\
\hline
\rule{0pt}{3mm}Drift     & 10\% & 96.74 & 0.08 & 96.59 \\
          & 20\% & 96.51 & 0.15 & 96.24 \\
          & 40\% & 95.34 & 0.44 & 94.60 \\
\hline
\rule{0pt}{3mm}Stuck-at Faults
          & 0.5\% & 96.70 & 0.16 & 96.40 \\
          & 1.0\% & 96.52 & 0.15 & 96.32 \\
          & 2.0\% & 96.06 & 0.35 & 95.57 \\

\hline
\end{tabular}
\end{table}
\begin{table}[!t]
\centering
\caption{Adaptive ADC sensing results using BS4NN membership accuracy.} 
\label{tab:adaptive_adc}
\setlength{\tabcolsep}{2pt}
\scriptsize
\resizebox{\columnwidth}{!}{%
\begin{tabular}{l|c|c|c|c|c}
\hline
Mode & Acc. & High-ADC & Effective
& Avg. Energy & Avg. Latency \\
 & (\%) & Share (\%) & Resolution & (nJ) & (ms) \\
\hline
\rule{0pt}{3mm}ADC11 fixed
& 97.1 & 0.000 & 11.0000 & 374.4 & 0.455 \\
ADC10 fixed-cal.
& 94.70 & 0.000 & 10.0000 & 341.7 & 0.422 \\
Adaptive ADC10
& 95.50 & 4.576 & 10.0480 & 337.7 & 0.448 \\
ADC9 fixed-cal.
& 95.53 & 0.000 & 9.0000 & 300.2 & 0.370 \\
Adaptive ADC9
& 95.36 & 0.012 & 9.0002 & 300.2 & 0.370 \\
ADC8 fixed-cal.
& 92.64 & 0.000 & 8.0000 & 266.4 & 0.329 \\
Adaptive ADC8
& 93.56 & 4.146 & 8.1297 & 274.1 & 0.437 \\
\hline
\end{tabular}}
\end{table}

\section{Conclusion}
\label{conclusion}
This paper presented EDICT, an event-driven
RRAM-CIM architecture that exploits temporal
sparsity in BS4NN inference. The results demonstrate
that event-driven execution substantially reduces
crossbar activity and energy consumption. Threshold
calibration and adaptive sensing mitigate membership
accuracy degradation at selected reduced ADC
resolutions, although selective refinement introduces
additional latency. Among the evaluated RRAM
non-idealities, conductance variation has the
strongest impact on inference reliability,
highlighting the importance of device-aware
design for temporal SNNs.

\section*{Acknowledgments}
This work was supported by the German Research Foundation (DFG) with project PLiM (DR 287/35-1, DR 287/35-2, and SH 1917/1-2), and by the German Ministry for Research, Technology, and Space (BMFTR) with project ExaVerse (grant number 01IW25003).
\bibliographystyle{IEEEtran}
\bibliography{references}

@article{THORPE2001,
  author  = {Thorpe, Simon and Delorme, Arnaud and Van Rullen, Rufin},
  title   = {Spike-based strategies for rapid processing},
  journal = {Neural Networks},
  volume  = {14},
  number  = {6-7},
  pages   = {715--725},
  year    = {2001}
}

@article{Zhao2024,
  author  = {Zhao, C. and Yu, Q. and Chen, Y. and Zhang, T. and Liu, S. and Pei, J. and Deng, L. and Shi, L.},
  title   = {Spike-based dynamic computing with asynchronous sensing-computing neuromorphic chip},
  journal = {Nature Communications},
  volume  = {15},
  number  = {1},
  pages   = {4463},
  year    = {2024}
}

@article{Kheradpisheh2022,
  author    = {Kheradpisheh, Saeed Reza and Mirsadeghi, Maryam and Masquelier, Timoth{\'e}e},
  title     = {{BS4NN}: Binarized Spiking Neural Networks with Temporal Coding and Learning},
  journal   = {Neural Processing Letters},
  year      = {2022},
  volume    = {54},
  number    = {2},
  pages     = {1255--1273}
}

@book{Gerstner2002,
  author    = {Gerstner, W. and Kistler, W. M.},
  title     = {Spiking Neuron Models: Single Neurons, Populations, Plasticity},
  publisher = {Cambridge University Press},
  address   = {Cambridge, UK},
  year      = {2002}
}

@article{apolinario2023adcless,
  author  = {Apolinario, M. P. E. and Kosta, A. K. and Saxena, U. and Roy, K.},
  title   = {Hardware/software co-design with {ADC}-less in-memory computing hardware for spiking neural networks},
  journal = {IEEE Transactions on Emerging Topics in Computing},
  volume  = {11},
  number  = {4},
  pages   = {938--951},
  year    = {2023}
}

@article{xiao2022accuracy,
  author  = {Xiao, T. P. and Feinberg, B. and Bennett, C. H. and Prabhakar, V. and Saxena, P. and Agrawal, V. and Agarwal, S. and Marinella, M. J.},
  title   = {On the accuracy of analog neural network inference accelerators},
  journal = {IEEE Circuits and Systems Magazine},
  volume  = {22},
  number  = {4},
  pages   = {26--48},
  year    = {2022}
}

@article{andrulis2024adcmodel,
  author  = {Andrulis, T. and Chen, R. and Lee, H.-S. and Emer, J. S. and Sze, V.},
  title   = {Modeling analog-digital-converter energy and area for compute-in-memory accelerator design},
  journal = {arXiv preprint arXiv:2404.06553},
  year    = {2024}
}

@article{peng2020neurosim,
  author  = {Peng, X. and Huang, S. and Jiang, H. and Lu, A. and Yu, S.},
  title   = {{DNN+NeuroSim V2.0}: An End-to-End Benchmarking Framework for Compute-in-Memory Accelerators for On-Chip Training},
  journal = {IEEE Transactions on Computer-Aided Design of Integrated Circuits and Systems},
  volume  = {40},
  number  = {11},
  pages   = {2306--2319},
  year    = {2021}
}

@article{neurosim,
  author  = {Chen, P.-Y. and Peng, X. and Yu, S.},
  title   = {{NeuroSim}: A Circuit-Level Macro Model for Benchmarking Neuro-Inspired Architectures in Online Learning},
  journal = {IEEE Transactions on Computer-Aided Design of Integrated Circuits and Systems},
  volume  = {37},
  number  = {12},
  pages   = {3067--3080},
  year    = {2018},
  month   = {Dec}
}

@misc{mnist,
  author       = {LeCun, Y. and Cortes, C. and Burges, C. J. C.},
  title        = {The {MNIST} Database of Handwritten Digits},
  howpublished = {\url{http://yann.lecun.com/exdb/mnist/}},
  year         = {2010}
}

@INPROCEEDINGS{chi2106prime,
  author={Chi, Ping and Li, Shuangchen and Xu, Cong and Zhang, Tao and Zhao, Jishen and Liu, Yongpan and Wang, Yu and Xie, Yuan},
  booktitle={2016 ACM/IEEE 43rd Annual International Symposium on Computer Architecture (ISCA)}, 
  title={{PRIME}: A Novel Processing-in-Memory Architecture for Neural Network Computation in {ReRAM}-Based Main Memory}, 
  year={2016},
  volume={},
  number={},
  pages={27-39}}

@INPROCEEDINGS{shafiee2016iscaac,
  author={Shafiee, Ali and Nag, Anirban and Muralimanohar, Naveen and Balasubramonian, Rajeev and Strachan, John Paul and Hu, Miao and Williams, R. Stanley and Srikumar, Vivek},
  booktitle={2016 ACM/IEEE 43rd Annual International Symposium on Computer Architecture (ISCA)}, 
  title={{ISAAC}: A Convolutional Neural Network Accelerator with {In-Situ} Analog Arithmetic in Crossbars}, 
  year={2016},
  volume={},
  number={},
  pages={14-26}}

@inproceedings{elarrassi2022rramcim,
  author    = {El Arrassi, Asmae and Gebregiorgis, Anteneh and El Haddadi, Anass and Hamdioui, Said},
  title     = {Energy-Efficient {SNN} Implementation Using {RRAM}-Based Computation In-Memory ({CIM})},
  booktitle = {2022 IFIP/IEEE 30th International Conference on Very Large Scale Integration (VLSI-SoC)},
  year      = {2022},
  pages     = {1--6}
}

@inproceedings{valentian2019rramsnn,
  author    = {Valentian, A. and Rummens, F. and Vianello, E. and Mesquida, T. and Lecat-Mathieu de Boissac, C. and Bichler, O. and Reita, C.},
  title     = {Fully Integrated Spiking Neural Network with Analog Neurons and {RRAM} Synapses},
  booktitle = {2019 IEEE International Electron Devices Meeting (IEDM)},
  year      = {2019}
}

@article{nguyen_2020,
author = {Nguyen, Hoang Anh Du and Yu, Jintao and Lebdeh, Muath Abu and Taouil, Mottaqiallah and Hamdioui, Said and Catthoor, Francky},
title = {A Classification of Memory-Centric Computing},
year = {2020},
issue_date = {April 2020},
publisher = {Association for Computing Machinery},
address = {New York, NY, USA},
volume = {16},
number = {2},
issn = {1550-4832},
journal = {J. Emerg. Technol. Comput. Syst.},
month = jan,
articleno = {13},
numpages = {26}
}

@inproceedings{hu2012hardware,
  title={Hardware realization of {BSB} recall function using memristor crossbar arrays},
  author={Hu, Miao and Li, Hai and Chen, Yiran and Wang, Xiaobin and Fick, David W and Pino, Robinson E},
  booktitle={Proceedings of the 49th Annual Design Automation Conference},
  pages={493--498},
  year={2012},
  organization={ACM}
}

@INPROCEEDINGS{Spiking_tang_2015,
  author={Tang, Tianqi and Xia, Lixue and Li, Boxun and Luo, Rong and Chen, Yiran and Wang, Yu and Yang, Huazhong},
  booktitle={2015 Design, Automation \& Test in Europe Conference \& Exhibition {(DATE)}}, 
  title={Spiking neural network with {RRAM}: Can we use it for real-world application?}, 
  year={2015},
  volume={},
  number={},
  pages={860-865}}

@inproceedings{sekonji_BS4NN,
  author    = {M. Javad Sekonji and Ali Mahani and
               Maryam Mirsadeghi and Mahdi Taheri},
  title     = {An {FPGA}-Based {SoC} Architecture with
               a {RISC-V} Controller for Energy-Efficient
               Temporal-Coding Spiking Neural Networks},
  booktitle = {2026 IEEE International Symposium on
               Circuits and Systems (ISCAS)},
  year      = {2026},
  pages     = {4573--4577},
  doi       = {10.1109/ISCAS66217.2026.11562212}
}

\end{document}